\documentclass[letterpaper, 10 pt, conference]{ieeeconf}  

\IEEEoverridecommandlockouts                              

\usepackage{cite}
\usepackage{graphicx}
\usepackage{mathptmx} 
\usepackage{times} 
\usepackage{bm}
\usepackage{amsmath} 
\usepackage{amssymb}  
\usepackage{mathrsfs}
\usepackage{multicol}
\usepackage{xcolor}
\newtheorem{remark}{Remark}

\newtheorem{lemma}{Lemma}
\usepackage{mathtools}
\usepackage{eucal}
\usepackage{url}

\graphicspath{{Figures/}}
\renewcommand{\baselinestretch}{.92}
\begin{document}

\title{\LARGE \bf
Autonomous navigation of interconnected tethered drones in a partially known environment with obstacles
}

\author{Michele Bolognini, Danilo Saccani, Fabrizio Cirillo and Lorenzo Fagiano
\thanks{This research has been supported by the Italian Ministry of University and Research (MIUR) under the PRIN 2017 grant n. 201732RS94 ``Systems of Tethered Multicopters''.}
\thanks{The authors are with the Dipartimento di Elettronica, Informazione e Bioingegneria, Politecnico di Milano, Piazza Leonardo da Vinci 32, Milan. {\tt\small \{michele.bolognini, danilo.saccani, lorenzo.fagiano\}@polimi.it}, {\tt\small fabrizio.cirillo@mail.polimi.it}}%
}

\maketitle
\thispagestyle{empty}
\pagestyle{empty}
\begin{abstract}
Systems of tethered multicopters are multi-copter drones connected one to the other by an electric tether providing energy and communication. They are capturing the interest of researchers and industry due to their versatility and prolonged flight time.
The tether enables continuous power supply from ground and fast, reliable, all-to-all communication.
Nevertheless, it couples the vehicles, introducing range limitations and challenging control and navigation problems, in particular in presence of obstacles that are not fully known a-priori.
To solve these challenges, a new approach based on a combination of off-line and real-time optimization is proposed.
An off-line mission planning method is used to find optimal configurations for these peculiar systems in the nominal environment, guaranteeing safety with regards to the presence of the tether and obstacles.
Furthermore, an on-line, real-time, reactive tracking algorithm based on Model Predictive Control is presented to bring the system to the aforementioned optimal configuration, coping with the presence of unexpected static obstacles.
Such procedure also ensures collision avoidance, both for the vehicles and for the tether connecting them.
The mentioned contributions are validated through simulation with realistic models of the drones and tethers.
\end{abstract}

\section{Introduction}
\begin{figure}
	\centering
	\includegraphics[width=.9\columnwidth]{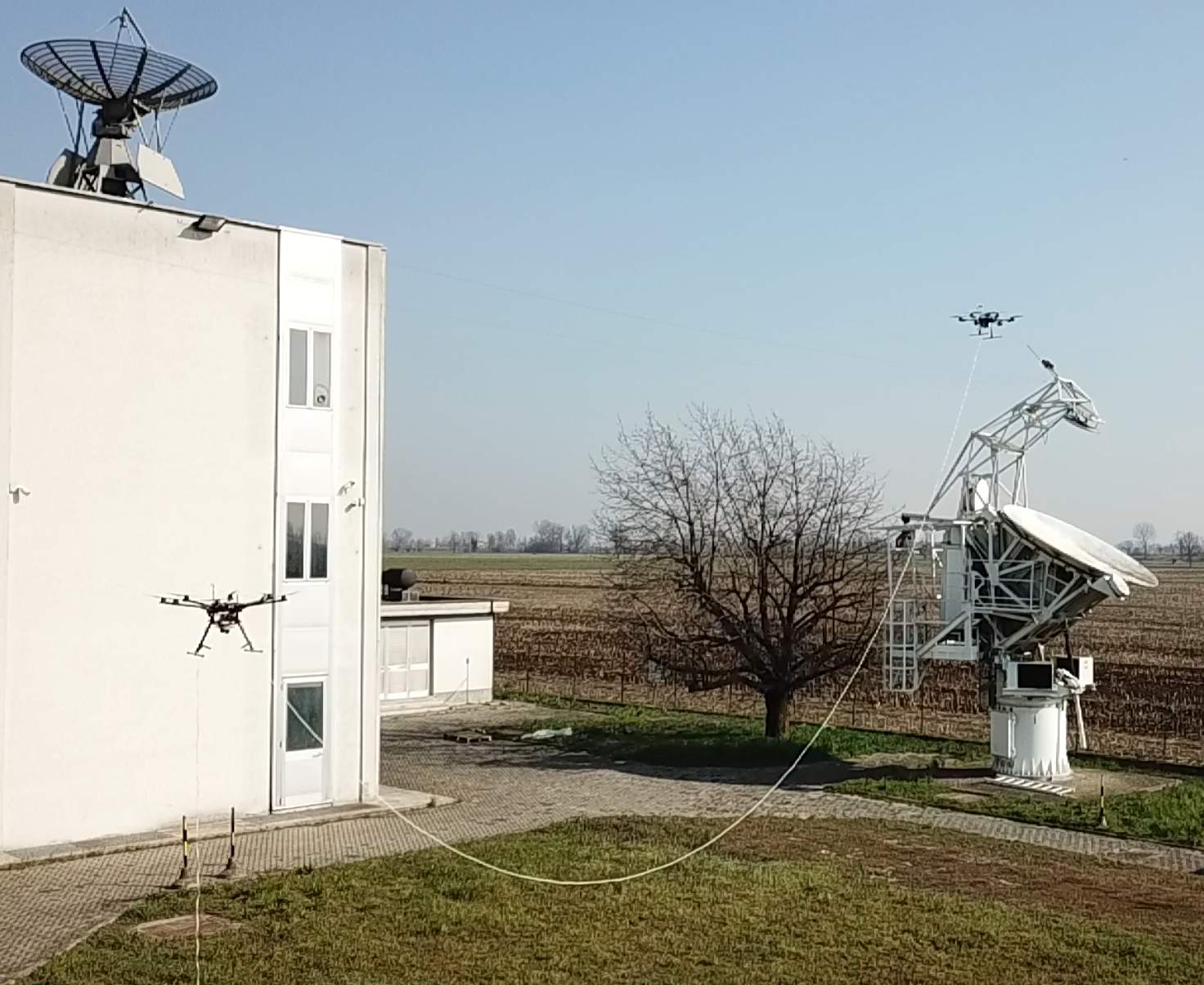}
	\caption{View of a STEM prototype composed of two drones during field tests in an outdoor facility of Politecnico di Milano at Spino d'Adda, Italy.}	
	\label{fig:stem}
\end{figure}

The ever-decreasing cost of UAVs (Unmanned Aerial Vehicles) has sparked a revolution in the last decades \cite{gallacher2016drone}.
In applications where uninterrupted operation of the vehicle is more important than its agility, limited battery life can be circumvented by supplying power through a cable \cite{boukoberine2019power}. 
Solutions have been proposed to regain some of the lost flexibility, where more than one aircraft is connected in a series topology by power supply tethers \cite{bolognini2020lidar, boukoberine2019power, fagiano2017systems}.
%
The autonomous operation of Systems of TEthered Multicopters (STEMs) poses new control challenges regarding movement planning and execution, regarding collision avoidance in particular.
In fact, both the drones and the tethers must be kept away from obstacles, and only the former are directly controllable.
Furthermore, tethers constrain the movement of the system significantly.
Addressing the resulting challenges in a sistematic way is the aim of this paper.
Fig. \ref{fig:stem} shows a real-world example of such a system, denoted as STEM, 
in action in a test site close to Politecnico di Milano, Italy.
The topic of trajectory generation for individual vehicles has been extensively researched, both in an on-line framework (MPC - Model Predictive Control \cite{bemporad2011decentralized,saccani2021autonomous}, Reinforcement Learning \cite{pham2018autonomous}) and in an off-line one ($A^*$, Potential Fields \cite{zhao2018survey}).
MPC can handle multiple inputs and constraints, which are also introduced in this work to guarantee safety.
Regarding multi-aircraft tethered systems, a few designs and control procedures have been proposed, dealing with control of the UAVs \cite{fagiano2017systems, kosarnovsky2019, tognon2015nonlinear} and of tether tension force \cite{tognon2014attitude}.
In some works, the tethers are assumed to have fixed length \cite{tognon2014attitude, kosarnovsky2019}, whereas in others they are extendable \cite{fagiano2017systems}, but the overall control challenges are the same.
The present work, instead, is loosely based on a preliminary contribution \cite{bolognini2020lidar}, extended here to the case of environments that are partially known a-priori.
Such a knowledge is in the form of a nominal model of the obstacles, which is exploited by an off-line mission planner to check if the goal position is reachable by the system and, if it is, to ensure convergence to it.
Then, a new reactive planner is introduced, based on MPC, which aims at avoiding collisions while navigating in the actual environment with limited sensor inputs.
With respect to \cite{bolognini2020lidar}, this work aims at reducing the probability of collisions with the environment through over-approximation of obstacles and a different usage of LiDAR (Light Detection And Ranging) readings in the formulation of a MPC problem, ensuring a feasible and safe trajectory is always available.

Owing to the relatively recent introduction of STEM, several research gaps still exist, pertaining to path planning and safe on-line trajectory generation.
This paper aims at addressing them through the following contributions:
\begin{itemize}
    \item the formulation of an optimal mission planner in a nominal environment, aiming at obtaining a reference configuration to be tracked by the tethered drones;
    \item the development of a reactive path planner based on MPC, capable of driving the system to the desired configuration while avoiding collisions with static obstacles, possibly different from the nominal ones, using range-limited sensors;
    \item the validation of the proposed techniques in simulations, with sophisticated drone and tether models.
\end{itemize}

\section{System description and modeling}
The nonlinear model of the considered system is comprehensively described in \cite{fagiano2017systems} and here summarized for completeness.
For the purposes of high-level planning, control and navigation, we adopt a linear approximation of the position-controlled system proposed in \cite{fagiano2017systems}.
	%

\subsection{The System of Tethered Multi-copters} \label{SS:nonlineModel}
We assume to have $N_d$ drones in series, that $i=N_d$ denotes the ``end-effector'' drone, and that the $i$-th drone is linked by tether $i$ to drone $i-1$ and by tether $i+1$ to drone $i+1$, with $i=1$, the first drone being connected by tether $1$ to the ground station.
Kinematic quantities are expressed with respect to an inertial, right-handed coordinate system $(x_f,y_f,z_f)$, with origin at ground level.
Thus the $(x_f,y_f)$ coordinates define a plane parallel to the ground and the $z_f$ direction is taken to be positive upwards.
The continuous time variable is $t\in\mathbb{R}$, while $k\in \mathbb{N}_{\geq0}$ the discrete one.
Bold symbols indicate vectors in the 3D space, $\cdot^T$ is the matrix transpose operation and $v_{(a:b)}$ denotes the entries from the $a$-th to $b$-th position of the generic vector $v$.

Without loss of generality, we adopt identical, symmetric quad-copter models, each described through six-degrees-of-freedom nonlinear equations.
This is a common choice in literature \cite{formentin2011flatness} and it is not fully reported here for the sake of brevity.
We denote the position of drone $i$ in space is $\bm{P}_i(t)=\left[P^{x_f}_i(t), P^{y_f}_i(t), P^{z_f}_i(t)\right]^T$.

Each autonomous quad-copter is endowed with a low level controller that stabilizes it and accepts position vectors as references to track in the form $\bm{P}_{ref}=[P^{x_f}_{ref},\,P^{y_f}_{ref},\,P^{z_f}_{ref}]^T$.
The reader is again referred to \cite{fagiano2017systems} for an example implementation of such low level controller.

\subsection{Control-oriented model}
The whole system's model entails a chain of nonlinear multi-copter models. 
However, if we assume that the tether forces are kept low, the low-level control system on each drone can reject their perturbing effects on the positioning precision. 
Then, the overall system behavior from the perspective of the high-level navigation strategy is well described by decoupled linear dynamics for each vehicle, as shown by the system response in \cite{fagiano2017systems}.
Moreover, a linear, time-invariant model allows us to include the system dynamics as linear constraints in a FHOCP (Finite Horizon Optimal Control Problem), while the coupling introduced by tethers can be considered in a MPC (Model Predictive Control) problem, as detailed in Section \ref{ss:OnlinePP}.
The control-oriented model is then a continuous time double integrator with state feedback for each drone:
\begin{equation}\label{eq:ct-system}
\begin{aligned}
\begin{bmatrix}
\dot{\bm{P}}(t)\\
\dot{\bm{V}}(t)
\end{bmatrix}
= \begin{bmatrix}
0^{3\times3} & \mathbb{I}^{3\times3} \\
-K_{vel}K_{pos} & -K_{vel}
\end{bmatrix}
\begin{bmatrix}
\bm{P}(t)\\
\bm{V}(t)
\end{bmatrix}
+
\begin{bmatrix}
0^{3\times3}\\
K_{vel}K_{pos}
\end{bmatrix}
\bm{P}_{ref}(t)
\end{aligned}
\end{equation}
where $\bm{V}(t) = \dot{\bm{P}}(t)\in \mathbb{R}^3$, $\bm{P}(t)\in \mathbb{R}^3$ are the drone velocity and position respectively and $0^{3\times3}$, $\mathbb{I}^{3\times3}$ are a matrix of zeros and the identity matrix.
Furthermore, we denote with:
\begin{equation}\label{eq:acceleration}
\bm{A}(t)=K_{vel}\left( K_{pos}\left(\bm{P}_{ref}(t)-\bm{P}(t)\right)-\bm{V}(t)\right)
\end{equation} 
the acceleration of the vehicle.
The matrices $K_{vel}$, $K_{pos}\in\mathbb{R}^{3\times3}$ are suitable gain matrices representing the state feedback that have to be tuned to obtain a closed loop response as close as possible to the one of the real system. 
	%
The continuous time model \eqref{eq:ct-system} is then converted to discrete time with sampling time $T_s$, obtaining the desired control-oriented model for the $i$-th drone:
\begin{equation}\label{eq:controlorientedmodelSingleDrone}
    x_i(k+1)=A_ix_i(k)+B_i\bm{u}_i(k)
\end{equation}
where $x_i(k)=[\bm{P}_i(k), \ \bm{V}_i(k)]^T \in \mathbb{R}^6$ is the state of the $i$-th position-controlled vehicle and $\bm{u}_i(k)=\bm{P}_{ref_{i}}\in\mathbb{R}^3$ its input.
Thus, the control-oriented model features as input the position reference $\bm{P}_{ref_{i}}(k)$ consistently with the nonlinear position-controlled model described in Section \ref{SS:nonlineModel}, and as state the position and velocity of the vehicle, making it possible to include in the FHOCP constraints on these quantities and the acceleration as well, through equation \eqref{eq:acceleration}.
Finally, the control-oriented model of the whole system composed of $N_d$ vehicles is defined as:
\begin{equation}\label{eq:controlorientedmodel}
    x(k+1)=A_s x(k)+B_su(k)
\end{equation}
where $x(k)\in\mathbb{R}^{6N_d}$ is a column vector containing the states of the vehicles, $u(k)\in\mathbb{R}^{3N_d}$ is the vector of inputs, while $A_s=diag(A_1, \dots, A_{N_d})$ and $B_s=diag(B_1, \dots, B_{N_d})$ are block-diagonal matrices defining the overall system dynamics.
Finally, let the selection matrix $\mathbb{P}_{xy}\in\mathbb{R}^{6N_d \times 2N_d}$ be defined such that $x(k)\mathbb{P}_{xy}=[x_{1_{(1:2)}}(k)^T, \dots, x_{N_{d_{(1:2)}}}(k)^T]^T$, i.e. it selects the drones' positions components along the $x_f$ and $y_f$ axes.

\subsection{Sensors}
All drones are endowed with a GPS (Global Positioning System) for absolute localization, and an IMU (Inertial Measurement Unit) with filtering algorithms to estimate reliably the full state.
They also deploy a $360^{\circ}$ wide, planar LiDAR, to locate obstacles in real time.
Its readings are exploited in the formulation of constraints for the FHOCP, in the form of a convex under-approximation of free space, as detailed in Section \ref{ss:convApproxFreeSpace}.
Each LiDAR is assumed to provide a vector $\delta(k)$ of $M=\frac{2\pi}{\alpha_s}$ measurements with angular resolution $\alpha_s$.
Each reading can be expressed as the vector $d_i(k)=\delta_i(k)[cos(\alpha_i), \ sin(\alpha_i)]^T$, $i=0,\dots,M-1$ where $\delta_i(k)$ is the measured distance between the drone and the closest obstacle in the direction $\alpha_i$.
If no obstacle is detected in the $\alpha_i$ direction, then the measurement $\delta_i(k)$ is equal to $R_L$, the maximum detection range.
Several LiDARs provide data with frequency in the order of $10$ Hz or greater.
Furthermore, the readings can be directly employed in formulating constraints with efficient approaches, as presented in Section \ref{S:proposedMethod}.
These two attributes make them convenient for real-time reactive planning.

\subsection{Environment}
We consider a 3D environment where the obstacles have constant cross-section along the vertical direction $z_f$ and infinite height.
Although this prevents us from describing some complex environments, in realistic scenarios obstacles often can be considered or over-approximated in this way.
Furthermore, a method for dealing with fully 3D obstacles has been presented in \cite{bolognini2020lidar} and can be directly implemented within the FHOCP framework presented here.
In order to introduce a safe distance margin from obstacles and to ease their treatment in the mathematical formulation of the problem, we consider them as elliptical hulls, containing their actual shape.
In this framework, each obstacle is described as a compact set with shape matrix $H_j$:
\begin{equation}
    \mathcal{O}_j\doteq \{ \chi\in \mathbb{R}^2 : \ (\chi-\chi_{c_{j}})^T H_j (\chi-\chi_{c_{j}})\leq 1 \}
\end{equation}
where $\chi_{c_j}$ is the center of the $j$-th obstacle and the set of all obstacles is defined as $\mathcal{O}\doteq \bigcup\limits_{j=1}^{N_o}\mathcal{O}_j$.
	%

\section{Problem formulation} 
Let us now introduce a new concept, in order to state the problem formulation for the problem at hand rigorously.
We gather the position of all the drones in a single vector, which we call \emph{configuration} of the system $\bm{C}(t) = \bigcup\limits_{i=1}^{N_d} \bm{P}_i(t)$.
A configuration is admissible with respect to the set of obstacles $\mathcal{O}$ if the positions of all the drones and the tethers connecting them belong to the free space $\bm{S}_{free} \doteq \mathbb{R}^2\setminus\mathcal{O}$ and the tether lengths are within a maximum value $\bar{l}$, and a minimum one $\underline{l}$:
\begin{align}
    &\bm{P}_{i_{(1:2)}} + \alpha \left(\bm{P}_{i+1_{(1:2)}}-\bm{P}_{i_{(1:2)}}\right) \in \bm{S}_{free} \nonumber\\
    &\quad i=0,\ldots,N_d, \quad\forall\alpha \in [0,1] \\
    & \underline{l} \leq \|\bm{P}_{i+1}-\bm{P}_{i}\|_2 \leq \bar{l} \quad i=0,\ldots,N_d-1.
    \label{eq:maxlength}
\end{align}
$\bm{P}_0$ denotes the position of the ground station, from here assumed equal to the origin of $(x_f,y_f,z_f)$.
$\bar{l}$ and $\underline{l}$ are bounds on the Euclidean distance between two drones and as such they do not account for cable sag. Therefore the upper bound $\underline{l}$ in particular shall be assigned a conservative value, lower than the real maximum length of the tether.
We define a twofold problem, as we want to obtain:
\begin{itemize}
    \item An off-line procedure that, given a set of obstacles $\mathcal{O}$ and an arbitrary target position in free space $\bm{P}_{goal}$, yields, if it exists, an admissible configuration $\bm{C}^*$ for the system such that the position of the last drone of the chain coincides with the goal: $\bm{P}_{N_d}^* = \bm{P}_{goal}$.
    \item An on-line path follower that tracks such configuration $\bm{C}^*$ so that the system converges to it from any arbitrary feasible starting configuration, while guaranteeing avoidance of collisions both with known obstacles $\mathcal{O}$ and with new and unknown ones the system may encounter during the flight.
\end{itemize}
We consider a high-level, centralized controller for solving the problems, that each drone can communicate with through the tethered network.

\section{Proposed method}\label{S:proposedMethod}
\subsection{Offline Configuration Planning}\label{ss:OfflineConf}
To obtain the optimal admissible configuration $\bm{C}^*$ that allows the leader drone to reach the target while avoiding obstacles, we state the following optimization problem to be solved off-line.
The adopted cost function is:
\begin{equation}\label{eq:costoffline}
    J(\bm{P}_i,\bm{P}_{goal})=\|\bm{P}_{goal}-\bm{P}_{N_{d}}\|^2_{W_{T}} + \sum^{N_{d}-1}_{i=0} \| \bm{P}_{N_{d}-i}-\bm{P}_{N_{d}-i-1} \|^2_{W_{D}}
\end{equation}
where $\| x\|^2_W \doteq x^TWx$.
In \eqref{eq:costoffline}, the first term aims at weighting the distance of the leader from the target, while the second one accounts for the distance between a drone and the subsequent one in the chain through the symmetric positive-definite weighting matrices $W_T$, $W_D\in \mathbb{R}^{3\times3}$.
To guarantee that the drones and the tether don't collide with an obstacle, the following constraints are introduced, where $\Hat{\bm{P}}_{i,\lambda} \doteq (\lambda \bm{P}_i+(1-\lambda) \bm{P}_{i+1})$:
\begin{subequations}
\begin{gather}
    (\Hat{\bm{P}}_{i,\lambda}-\chi_{c_j})^T H_j (\Hat{\bm{P}}_{i,\lambda}-\chi_{c_j})>r(\theta) + \epsilon, \nonumber \\ \forall \lambda \in [0,1], \ \ \ j = 1,\dots,N_O, \ \ \ i =1,\dots,N_d-1  \label{seq:ellipsline}\\
    \underline{l}\leq\| \bm{P}_i-\bm{P}_{i-1} \|\leq \bar{l}, \ i =1,\dots,N_d \label{seq:maxleng}\\
    P^{z_f}_i \geq \underbar{z}_i + z_{margin}, \ \ \ \ \ i =1,\dots,N_d, \label{seq:zeq}
\end{gather}
\end{subequations}
where $r(\theta)$ is the radius of the ellipsoid and $\epsilon$ is a user-selected safety distance from the obstacles.
In particular, constraint \eqref{seq:ellipsline} ensures that all the possible convex combinations of the position of the two drones lay outside the ellipsoidal set by a distance $\epsilon$. 
The following nonlinear program (NLP) is thus obtained:
\begin{gather}\label{eq:ConfigOptProblem}
	\min_{\bm{P}_1,\dots,\bm{P}_{N_d}} J(\bm{P}_i,\bm{P}_{goal}) \\
			\text{subject to:} \quad \eqref{seq:ellipsline}, \eqref{seq:maxleng}, \eqref{seq:zeq}. \nonumber
\end{gather}    
\subsection{Convex Approximation of Free Space}\label{ss:convApproxFreeSpace}
\begin{figure}
	\centering
	\includegraphics[width=.8\columnwidth]{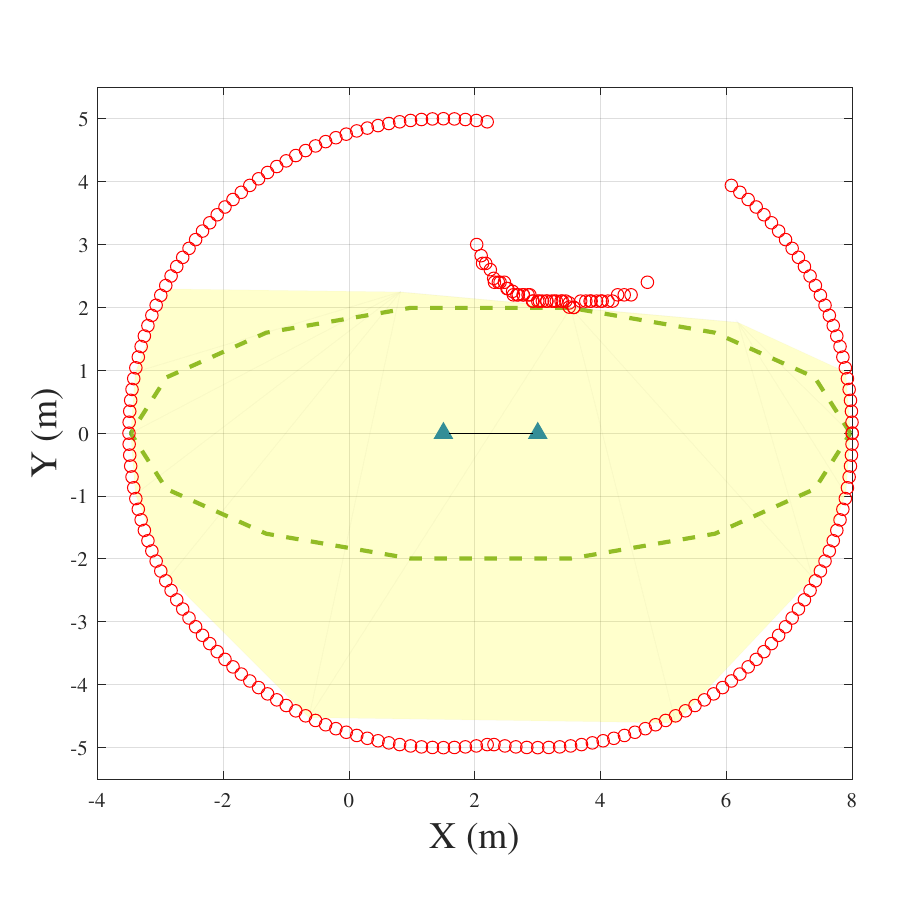}
	\caption{A representation of the described quantities. The triangles represent two connected drones. The red points represent the merged LiDAR readings $\mathcal{L}_{i,i+1}(k)$, the dashed line depicts the discretized ellipsoid and the yellow area corresponds to the convex approximation of free space.}	
	\label{fig:poly}
\end{figure}
To derive a set representing an obstacle-free area for two consecutive drones and the tether, we exploit the definition of convexity and we derive a set containing two consecutive vehicles.
Let $\mathcal{L}_i(k) \doteq \{ d_{0}(k),\dots, d_{M-1}(k) \} \in \mathbb{R}^M$ be the set containing the LiDAR measurements of the $i$-th drone at time $k$.
To obtain the non-convex obstacle-free area defined by the LiDARs readings of two consecutive drones $i$ and $i+1$, we firstly define the set of overlapping measurements:
\begin{align}
    &\mathcal{L}_{d}(k)=\{ d_m(k)  \in \mathcal{L}_i(k), \ d_n(k) \in \mathcal{L}_{i+1}(k): 
    \nonumber \\
    &\|d_m(k)-P_{i+1_{(1:2)}}(k)\|_2<R_L  \land \|d_m(k)-P_{i_{(1:2)}}(k)\|_2 = R_L, 
    \nonumber \\
    &\|d_n(k)-P_{i_{(1:2)}}(k)\|_2<R_L  \land \|d_n(k)-P_{i+1_{(1:2)}}(k)\|_2 = R_L, 
    \nonumber \\
    \ & \forall m,n = 0, \dots, M-1  \}
\end{align}
Thus, the merged readings are:
\begin{equation}
    \mathcal{L}_{i,i+1}(k) = \mathcal{L}_{i}(k) \cup \mathcal{L}_{i+1}(k) \setminus \mathcal{L}_{d}(k).
\end{equation}
We denote with $L_{i,i+1}(k)$ the cardinality $|\mathcal{L}_{i,i+1}(k)|$ of the merged readings.
Starting from the set $\mathcal{L}_{i,i+1}(k)$, the goal is to derive the largest convex polytopic set containing the two vehicles.
To do so, we propose a two step procedure: (i) we solve a Linear Problem (LP) to compute the largest ellipsoidal set in $\mathcal{L}_{i,i+1}(k)$ with major axis directed along the tether (ii) we derive a polytopic under-approximation of the ellipsoidal set and we iteratively expand its vertices to maximize the area of the polytope. 
Let us consider the equation of an ellipsoid in the Cartesian plane:
\begin{equation}
    k_1\Tilde{x}(x,y)^2 + k_2\Tilde{y}(x,y)^2 = 1,
\end{equation}
and let us define the functions $\Tilde{x}:\mathbb{R}\times \mathbb{R}\rightarrow \mathbb{R}$, $\Tilde{y}:\mathbb{R}\times \mathbb{R}\rightarrow \mathbb{R}$, taking into account its offset from the origin and its rotation around it:
\begin{gather}
    \Tilde{x}(x,y) = (x-x_0)cos(\alpha) + (y-y_0)sin(\alpha) \\
    \Tilde{y}(x,y) = (y-y_0)cos(\alpha) + (x-x_0)sin(\alpha) \nonumber
\end{gather}
where $(x_0,y_0)$ is the center of the ellipsoid and $\alpha$ is the angle of the rotation of its major axis. 
To obtain the set with maximum surface area in $\mathcal{L}_{i,i+1}(k) \doteq \{ d_{0}(k),\dots, d_{L_{i,i+1}(k)-1}(k) \}  $ we solve the following LP:
\begin{align} \label{eq:ellipsoidal}
    \min_{k_1,k_2} \ \ \ & k_1+k_2 \\
			&\text{subject to} \nonumber \\
			 &k_1\Tilde{x}(P_{i_1}(k),P_{i_2}(k)) + k_2\Tilde{y}(P_{i_1}(k),P_{i_2}(k)) \leq 1, \nonumber \\ 
			 &k_1\Tilde{x}(P_{i+1_{1}}(k),P_{i+1_{2}}(k)) + k_2\Tilde{y}(P_{i+1_{1}}(k),P_{i+1_{2}}(k)) \leq 1, \nonumber \\ 
			 &k_1\Tilde{x}(d_{m}) + k_2\Tilde{y}(d_{m}(k)) \geq 1, \ \ \ \forall m=0,\dots, L_{i,i+1}(k)-1 \nonumber,
\end{align}
where the first two constraints impose the membership of the position of the drones to the ellipsoidal set while the last one ensures that LiDAR measurements $\mathcal{L}_{i,i+1}(k)$ lie outside the set.
Then, the convex-hull of samples placed on the ellipsoid at a selected constant angular distance one from the other allows us to obtain its discretized under-approximation as shown in Fig. \ref{fig:poly}. This is exploited as a starting base to build a polytopic under-approximation of the free space $\mathcal{D}_{j}(k)$, $j = 1,\dots,N_d$, according to the procedure described in Section III-A of \cite{saccani2021autonomous}, where the obtained vertices are iteratively expanded until they reach a LiDAR reading. To take into account the dimensions of the vehicles, its maximum encumbrance is removed from the LiDAR readings before the computation of the convex under-approximation of the free space.
The result of this elaboration is summarized in Fig. \ref{fig:poly}.
\begin{remark}
By construction, the proposed algorithm ensures that the current position $(x_f,y_f)$ of two consecutive vehicles $x_{i_{(1:2)}}(k)$, $x_{i+1_{(1:2)}}(k)$ and their tether is contained in the convex under-approximation of the free-space $\mathcal{D}_{j}(k)$, i.e. a safe set. 
\end{remark}

Finally, we collect the $N_d -1$ convex polytopes computed at time $k$ for each pair of drones in the following set:
\begin{equation}
    \mathcal{S}(k)=\{ \mathcal{D}_{j}(k), j = 1,\dots, N_d \}
\end{equation}
\subsection{Online Path Following}\label{ss:OnlinePP}
A real-time path following strategy is now necessary, to have the system state track and converge to the configuration $\bm{C}^*$ obtained in Section \ref{ss:OfflineConf}.
To derive an approach able to react to unexpected obstacles, we rely only on real-time information provided by the LiDARs.
To guarantee feasibility in a receding horizon fashion, we aim at finding, for each vehicle and at each time instant, a trajectory that ends with position inside the obstacle-free regions $\mathcal{S}(k)$ and null velocity at the end the prediction horizon $N\in \mathbb{N}$.
The leader drone sequentially tracks the terminal positions of all drones $\bm{C}^*$, one at a time and in order, from $i$ to $N_d$.
When one is reached within a certain distance, the setpoint switches to the following one, up until the last.
These are collected in the vector $\Hat{C} = [\bm{C}_{1:3}^{*T}, \bm{C}_{4:6}^{*T}, \ldots, \bm{C}_{3N_d-2,3N_d}^{*T}]^T \in \mathbb{R}^{3N_d}.$ 
The follower drones (i.e. from the first to the $N_d-1$-th) are given as reference at time $k$ a point in space belonging to the line connecting the following drone to its goal, at an arbitrary, user-defined distance $\bar{d}_i$ behind it:
\begin{align}
    &\bm{P}_{ref_{i}}(k) = \frac{\bm{P}_{i+1}(k) - \bm{P}_{ref_{i+1}}(k)}{\|\bm{P}_{i+1}(k) - \bm{P}_{ref_{i+1}}(k)\|}\left(\|\bm{P}_{i+1}(k) - \bm{P}_{ref_{i+1}}(k)\| + \bar{d}_i\right)\nonumber \\ &i = 1,\ldots,N_d-1.
\end{align}
This approach aligns each drone behind the following one, allowing the latter maximum freedom to move towards its goal.
Thus, at each time step $k$ the vector of position references for all the drones is defined as $P_t(k)=[\bm{P}_{t_1}(k)^T, \dots \bm{P}_{t_{N_d}}]^T$.
Let us denote with $x(j|k)$ the state of system \eqref{eq:controlorientedmodel} at time $k+j$ predicted at time $k$.
To track the position references $P_t(k)$ we consider the following cost function:
\begin{equation}
    J(x(k),P_t(k)) = \sum_{j=1}^{N} \sum_{i=1}^{N_d} \| \bm{x}_{i_{(1:3)}}(j|k)-\bm{P}_{t_{i}}(k) \|^2_Q
\end{equation}
where $Q\in\mathbb{R}^{3\times3}$ is a symmetric positive-definite weighting matrix.
Now, denoting the vector of decision variables $U=[u(0|k)^T,\dots,u(N-1|k)^T]^T \in \mathbb{R}^{3N_dN}$, we can state the FHOCP $\mathscr{P}(x(k),\mathcal{S}(k),P_t(k))$:
\begin{subequations}\label{eq:LTV-MPC}
	\begin{gather}	
			\min_{U} J(x(k),P_t(k)) \\
			\text{subject to} \nonumber \\
			x(j|k) = A_sx(j-1|k)+B_su(j-1|k), \ \ \	\forall j \in \mathbb{N}_{1}^{N}, \label{seq:dynam} \\	
			-\bar{\bm{A}}\leq K_{vel}\left( K_{pos}\left(\bm{u}_i(j|k))-\bm{x}_{i_{(1:3)}}(j|k)\right)-\bm{x}_{i_{(4:6)}}(j|k)\right) \leq \bar{\bm{A}}, \nonumber \\
	\forall j \in \mathbb{N}_{0}^{N-1}, \ \ \ \ \forall i \in \mathbb{N}_{1}^{N_d}, \label{seq:acc}\\
	-\bar{\bm{V}}\leq \bm{x}_{i_{(4:6)}}(j|k) \leq \bar{\bm{V}}, \ \ \ \forall j \in \mathbb{N}_{0}^{N}, \ \ \ \forall i \in \mathbb{N}_{1}^{N_d}, \label{seq:vel}\\
			x_{i_{(1:2)}}(j|k) \in \mathcal{D}_i\cap \mathcal{D}_{i+1}, \ \ \ 
    		\forall j \in \mathbb{N}_{0}^{N}, \ \ \ \forall i \in \mathbb{N}_{1}^{N_d-1}, \label{seq:stateconstr}\\
			x_{N_{d_{(1:2)}}}(j|k) \in \mathcal{D}_{N_{d}}, \ \ \ \forall j \in \mathbb{N}_{0}^{N}, \label{seq:stateconstrEnd}\\
			\| x_{i+1_{(1:2)}} - x_{i_{(1:2)}} \|_2^2 \geq \underline{l}^2,  \ \ \ \forall i \in \mathbb{N}_{0}^{N_d-1}, \label{seq:lengthteth_noconv}\\
			 \| x_{i+1_{(1:2)}} - x_{i_{(1:2)}} \|_2^2 \leq \bar{l}^2,  \ \ \ \forall i \in \mathbb{N}_{0}^{N_d-1}, \label{seq:lengthteth_conv}\\
			x_{i_{(3)}}(j|k)  \geq \underbar{z}_i + z_{margin},\ \ \ \forall j \in \mathbb{N}_{0}^{N},  \ \ \ \forall i \in \mathbb{N}_{1}^{N_d}, \label{seq:z} \\
	     	\bm{x}_{i_{(4:6)}}(N|k)=\bm{0}^{3\times1},  \ \ \ \forall i \in \mathbb{N}_{1}^{N_d}, \label{seq:terminalState}
	     	\\
			x(0|k) = x(k) \label{seq:initialcond}
\end{gather}
\end{subequations}
where all inequalities and equalities are element-wise, $\mathbb{N}_a^b=\{ n\in\mathbb{N} \ |\ a\leq n\leq b\}$ and $\bar{A}$, $\bar{V}$ are the vehicle's maximum acceleration and velocity vectors, assumed here for simplicity to be identical for all the vehicles.
The FHOCP \eqref{eq:LTV-MPC} presents linear constraints for the system's dynamics \eqref{seq:dynam}, acceleration \eqref{seq:acc}, velocity \eqref{seq:vel} and position \eqref{seq:stateconstr}, \eqref{seq:stateconstrEnd}, while the nonlinear constraint \eqref{eq:maxlength} defining the maximum and minimum tether lengths, is imposed through the non-convex quadratic constraint \eqref{seq:lengthteth_noconv} and the convex one \eqref{seq:lengthteth_conv}.
Finally, linear constraints are imposed on the altitude of the vehicle \eqref{seq:z}, on the terminal state \eqref{seq:terminalState} and on the initial condition \eqref{seq:initialcond}.
Note that although $\underbar{z}_i$ is in principle nonlinear, its value is calculated a each time step, before solving the problem, and assumed constant until the next iteration, therefore \eqref{seq:z} is linear.
Thus, the FHOCP $\mathscr{P}(x(k),\mathcal{S}(k),P_t(k))$ is a non-convex quadratically constrained quadratic program (QCQP), where the non-convex constraint is \eqref{seq:lengthteth_noconv}. Although non-convex, the problem structure can be exploited to efficiently find a local minimizer with general-purpose nonlinear optimization algorithms, such as Interior Point OPTimizer (IPOPT) \cite{wachter2006implementation}.
We denote the solution of the FHOCP \eqref{eq:LTV-MPC} as $U^*(x(k),\mathcal{S}(k),P_t(k))$.
Furthermore, let us denote with $k^*(k)\leq k$ the latest sampling instant leading to a feasible FHOCP $\mathscr{P}(x(k^*(k)),\mathcal{S}(k^*(k)),P_t(k^*(k)))$.
Due to the time-varying nature of state constraints, the recursive feasibility of the problem is no more guaranteed with standard receding horizon strategies.
Thus to guarantee the existence of a feasible problem at each time step, we embed the FHOCP \eqref{eq:LTV-MPC} in the following receding horizon strategy, similarly to the one presented in \cite{saccani2021autonomous}:
\\
\\
\noindent\textbf{Algorithm 1}: Receding horizon strategy
\begin{itemize}
\item[\textbf{1)}] At time $k$ compute the set $\mathcal{S}(k)$ containing the safe sets for all the pairs of drones.
\item[\textbf{2)}] 
\begin{itemize}
\item[\textbf{if\;\;}] $\mathscr{P}(x(k),\mathcal{S}(k),P_t(k))$ is feasible, apply to the system the first control input in the optimal sequence $U^*(x(k),\mathcal{S}(k),P_t(k))$. Store the set $\mathcal{S}(k)$ as $\mathcal{S}(k^*(k+1))$ and set $k^*(k+1)=k$.
\item[\textbf{else}] solve $\mathscr{P}(x(k),\mathcal{S}(k^*(k)),P_t(k))$ and apply to the system the first control input in the optimal sequence $U^*(x(k),\mathcal{S}(k^*(k)),P_t(k))$. Set $k^*(k+1)=k^*(k)$.
\end{itemize}
\item[\textbf{3)}]  set $k=k+1$ and go to \textbf{1)}.
\end{itemize} 
The time-invariant nature of the environment considered in this work implies that the safe sets $\mathcal{D}_{j}(k)$ depend only on the system state $x(k)$.
The proposed MPC approach is not a static state-feedback law, but a dynamic controller with internal states $k^*(k)$ and inputs $x(k)$ and $P_t(k)$:
\begin{equation}\label{eq:MPC-law}
	\begin{array}{rcl}
	 u(k)&=&\kappa(x(k),k^*(k),P_t(k))\\
	 k^*(k+1)&=&\eta(x(k),k^*(k))
	 \end{array}
\end{equation}
where functions $\kappa:\mathbb{R}^{6N_d}\times\mathbb{Z}\times\mathbb{R}^{3N_d}\rightarrow\mathbb{R}^{3N_d}$ and $\eta:\mathbb{R}^{6N_d}\times\mathbb{Z}\rightarrow\mathbb{Z}$ are implicitly defined by Algorithm 1 leading to the following closed loop system:
\begin{equation}\label{eq:MPC-cl}
\begin{array}{rcl}
x(k+1)&=&Ax(k)+B\kappa(x(k),k^*(k),P_t(k))\\
k^*(k+1)&=&\eta(x(k),k^*(k))
\end{array}	
\end{equation}
The role of variable $k^*(k)$ is to guarantee the existence of a feasible FHOCP at each time step despite the time-varying nature of the safe convex set $\mathcal{S}(k)$.  
\begin{remark}
The guaranteed existence of a feasible FHOCP holds only when unknown but static obstacles are considered in the problem. When the environment is dynamic, additional assumptions must be considered and it is currently subject of our research. 
\end{remark}
\begin{lemma} \label{lm:recursive feasibility}
Assume that at time $k=k_0$, the FHOCP \eqref{eq:LTV-MPC} is feasible and $x(k_0)\mathbb{P}_{xy} \in \bm{S}_{free}$, $(\bm{P}_{i+1_{(1:2)}}(k_0)-\bm{P}_{i_{(1:2)}}(k_0))\in\bm{S}_{free}$ , $\forall i\in\mathbb{N}_1^{N_d-1}$ i.e. the drones and the tethers are initially in an obstacle-free region. Then, by applying Algorithm 1, the trajectory of the close loop system \eqref{eq:MPC-cl} is such that $x(k)\mathbb{P}_{xy} \in \bm{S}_{free}$, $(\bm{P}_{i+1_{(1:2)}}-\bm{P}_{i_{(1:2)}})\in\bm{S}_{free}$, $\forall k >k_0$.
\end{lemma}
\begin{proof}
We prove Lemma \ref{lm:recursive feasibility} for $k=k_0+1$; since $k_0$ is a generic sampling instant, the result will then follow by induction.
At time $k=k_0$ the FHOCP \eqref{eq:LTV-MPC} is feasible and $k^*(k_0+1)$ is set equal to $k_0$. Let us denote, $\forall k\geq k_0$ the optimal input sequence $U^*(k)=[u^*(0|k)^T, \dots, u^*(N-1|k)^T]$ obtained by solving either $\mathscr{P}(x(k),\mathcal{S}(k),P_t(k))$ or $\mathscr{P}(x(k),\mathcal{S}(k^*(k)),P_t(k))$ and leading to the optimal state trajectory $X^*(k)=[x^*(1|k)^T, \dots, x^*(N|k)^T]$, where $x^*(N|k)$ is a steady state for system \eqref{eq:controlorientedmodel} (see constraint \eqref{seq:terminalState}).
At time $k_0+1$, there are only two possibilities:\\
\noindent\textbf{A)} If $\mathscr{P}(x(k_0+1),\mathcal{S}(k_0+1),P_t(k_0+1))$ is feasible, $x(k_0+1)\mathbb{P}_{xy}\in\mathcal{S}(k)$, see $\eqref{seq:stateconstr}$ $\eqref{seq:terminalState}$.\\
\noindent\textbf{B)} Conversely if $\mathscr{P}(x(k_0+1),\mathcal{S}(k_0+1),P_t(k_0+1))$ is not feasible, the problem $\mathscr{P}(x(k_0+1),\mathcal{S}(k^*(k_0+1)),P_t(k_0+1))$ is solved, where a sub-optimal solution can be easily built by considering the tail of $U^*(k^*(k_0+1))=U^*(k_0)$, i.e. $[u^*(1|k^*(k_0+1))^T, \dots, u^*(N|k^*(k_0+1)^T, 0^{1\times 3N_d}]$, since the terminal state of $X^*(k^*(k_0+1))=X^*(k_0)$ is a steady state for the system \eqref{eq:controlorientedmodel} (see \eqref{seq:terminalState}). Thus, in this case we have $x(k_0+1)\mathbb{P}_{xy}\in \mathcal{S}(k^*(k_0+1))$.
\\
\noindent Therefore in both cases \textbf{A)} and \textbf{B)} $x(k_0+1)\mathbb{P}_{xy}\in \mathcal{S}(j) $, with $j\leq k_0+1$. Now, by construction each convex polytope $\mathcal{D}_j(k)\in \mathcal{S}(k)$ is an under-approximation of the obstacle-free region containing two drones and, due to its convexity, also the segment $(\bm{P}_{i+1_{(1:2)}}-\bm{P}_{i_{(1:2)}})$ representing the tether. We thus demonstrated that $x(k_0)\mathbb{P}_{xy} \in \bm{S}_{free}$, $(\bm{P}_{i+1_{(1:2)}}(k_0)-\bm{P}_{i_{(1:2)}}(k_0))\in\bm{S}_{free}$ $\Rightarrow$ $x(k_0+1)\mathbb{P}_{xy} \in \bm{S}_{free}$, $(\bm{P}_{i+1_{(1:2)}}(k_0+1)-\bm{P}_{i_{(1:2)}}(k_0+1))\in\bm{S}_{free}$.
\end{proof}
\begin{remark}
Lemma 1 guarantees an obstacle free-trajectory for the control-oriented model \eqref{eq:controlorientedmodel}, however the real system described in Section \ref{SS:nonlineModel} exhibits a mismatch with respect to the model \eqref{eq:controlorientedmodel}. This mismatch can be estimated and bounded with suitable uncertainty quantification techniques (see e.g. \cite{milanese2013bounding,lauricella2020set}) and it can be considered with suitable robust approaches (see e.g. \cite{mayne2005robust,bemporad1999robust}). In our simulation tests using a simulator based on the nonlinear model presented in \cite{fagiano2017systems}, we never observed any collision with obstacles, notwithstanding the model mismatch.
\end{remark}

	%

\section{Results}
\begin{figure*}
	\centering
	\includegraphics[width=\columnwidth]{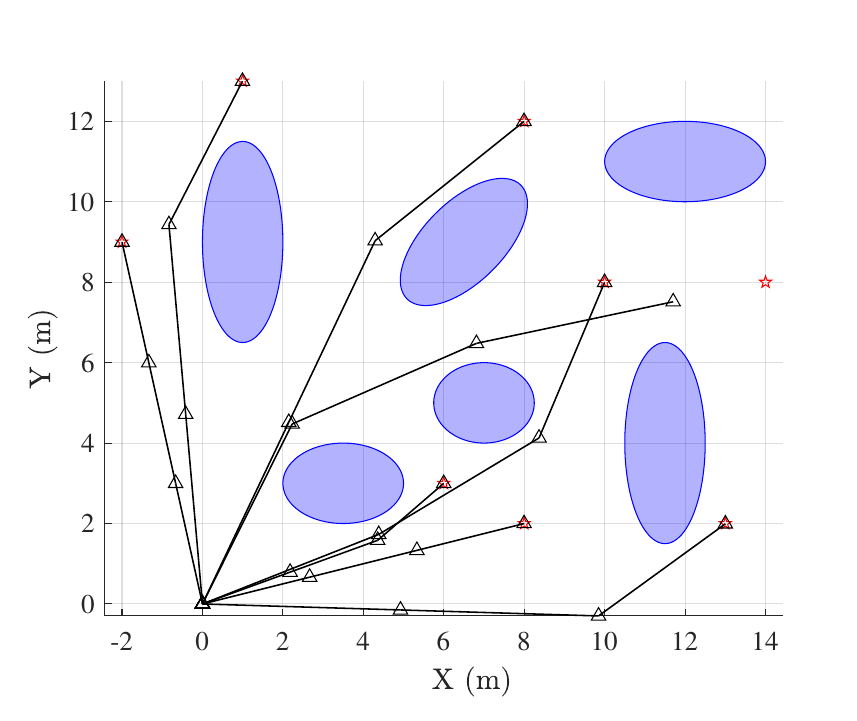}
	\includegraphics[width=.9\columnwidth]{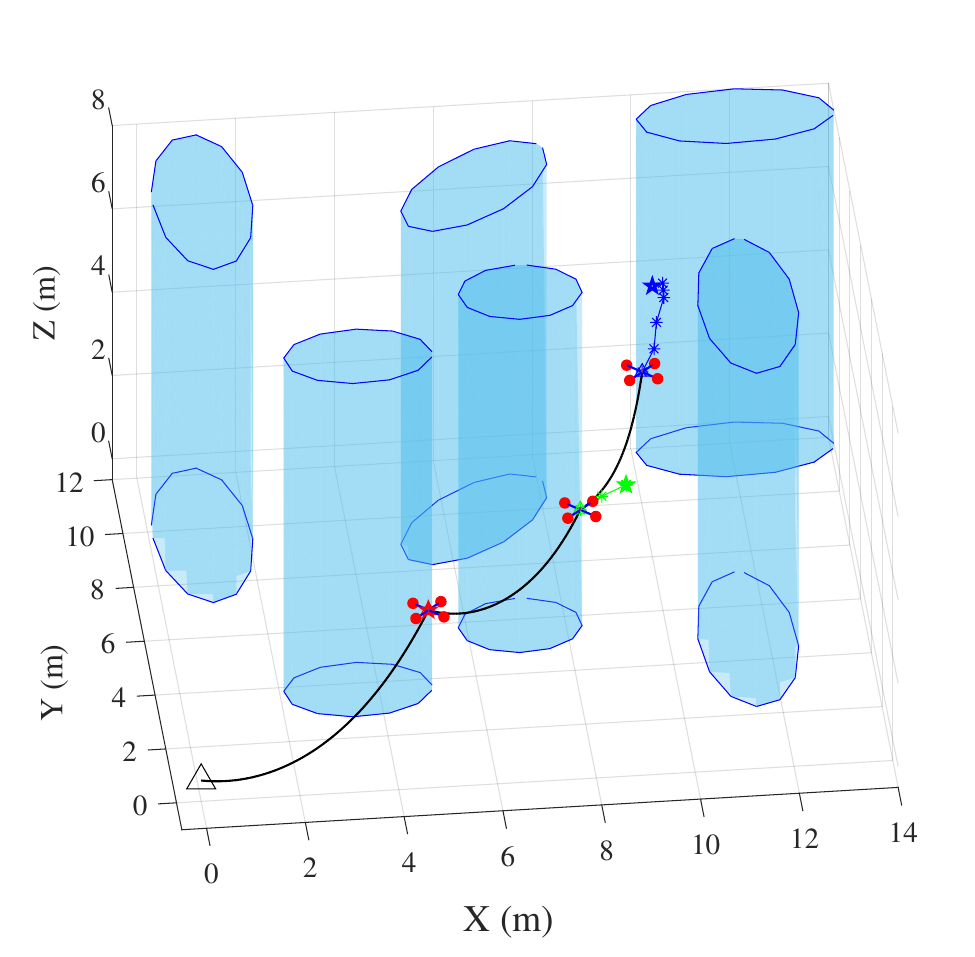}
	\caption{A representation (left) of several runs of the off-line optimization. Each depicted configuration is the optimal solution of problem \eqref{eq:ConfigOptProblem} with the goal of the leader drone (red star) as input. Note that for $\bm{P}_{goal,1:2} = (14,8)$ the target is unreachable, due to the limitations on tether length.\\
	3D view (right) of a simulation.}	
	\label{fig:offlineOpt}
	\label{fig:sim3d}
\end{figure*}

The described procedures were tested in simulations on an Intel Core i7 (2.8 GHz, 16 GB) on MATLAB 2021a, considering a system of three drones and a ground station.
Results of our simulations (Fig. \ref{fig:offlineOpt}) show that the configuration planning procedure finds admissible solutions for the optimal configuration $\bm{C}^*$ in various scenarios.
Furthermore, simulations of the on-line configuration tracking algorithm with a sampling time $T_s=0.5$ s show that the system tends to the desired state, while each follower tries to position itself behind the next drone during the flight, see Fig. \ref{fig:sim3d}.
This is the case in the presence of previously unknown obstacles too.
Even though adding an obstacle in an arbitrary position could in principle make a previously optimal configuration not admissible, when this happens the system can converge to a slightly different one where the leader drone still ends up in $\bm{P}_{goal}$.
It should also be noted that the MPC problem described in Section \ref{ss:OnlinePP} exhibits a non-convex quadratic constraint, and has an average solution time of $0.23$ s .
Though it depends on the hardware, such a solution time allows applications of this framework in safety critical environments.
Furthermore, the solution process can be decentralized and tackled by each drone's on board computer.
In fact, the nature of constraints is such that they only affect pairs of connected drones at most, thus the problem can be solved cooperatively by each agent calculating the next best control action for itself, as long as it has access to the positions and LiDAR readings of the previous and next drones to formulate suitable obstacle avoidance constraints.

\section{Conclusion}
An approach to navigate systems of tethered multicopters in a partially known environment has been presented, where an off-line approach computes the optimal configuration to reach a target considering the known obstacles, and a real-time MPC algorithm allows to reach the desired configuration despite the presence of unexpected obstacles.
A novel approach to approximate the free-space with a convex polytope able to guarantee that the vehicles and tethers remain in an obstacle-free area has been used, together with a strategy able to guarantee the existence of a feasible problem at each time step and consequently guarantee obstacle avoidance.

\bibliographystyle{IEEEtran}
\bibliography{bibliography}
\end{document}